\documentclass{article}
\usepackage[utf8]{inputenc}
\usepackage{spconf,amsmath,graphicx}
\usepackage{subcaption}
\usepackage{booktabs}
\usepackage{adjustbox}
\usepackage{multirow}
\usepackage{bbding}
\usepackage{xcolor}
\usepackage{amsfonts}
\usepackage{float}
\usepackage{scrextend}
\usepackage{calc}
\usepackage{amssymb}
\usepackage{amstext}
\usepackage{amsthm}
\usepackage{multicol}
\usepackage{enumitem}
\usepackage{url}

\title{Accurate Battery Health Estimation with Uncertainty Awareness}

\vspace{-2mm}

\vspace{-3mm}

\name{\begin{tabular}{c}
Amira Bellali$^{1}$ \qquad Mamadou Keita$^{1}$ \qquad Abdessamad AitElCadi$^{1}$\\
      Mohamed Amine Boudia$^{1}$ \qquad Smail Niar$^{1}$ \qquad Hamza Ouarnoughi$^{2}$
\end{tabular}\vspace{2pt}}
\vspace{-3mm}
\address{
$^{1}$LAMIH UMR CNRS 8201, Université Polytechnique Hauts-de-France, Valenciennes, France\\
$^{2}$College of Computing and Informatics, University of Sharjah, Sharjah, United Arab Emirates
}

\begin{document}
\ninept
\maketitle

\setlength{\abovedisplayskip}{2pt}
\setlength{\belowdisplayskip}{2pt}
\setlength{\abovedisplayshortskip}{1pt}
\setlength{\belowdisplayshortskip}{1pt}

\setlength{\parskip}{1pt}

\setlength{\textfloatsep}{3pt}
\setlength{\floatsep}{3pt}
\setlength{\intextsep}{3pt}

\setlength{\jot}{2pt}





\begin{abstract}
\vspace{-2mm}

Lithium-ion batteries are central to the electrification of
transportation, making reliable State-of-Health (SOH) monitoring an economic and safety imperative for electric-vehicle Battery Management Systems (BMS). However, SOH estimation remains challenging due to limited validation on heterogeneous data, difficulty capturing both local patterns and long-term degradation dependencies, and the lack of reliable uncertainty estimates. We propose \textit{BEM-SOH}, a bidirectional evidential Mamba network that combines multi-scale convolutions, a bidirectional Mamba encoder, attention pooling, and an evidential regression head to estimate SOH together with aleatoric and epistemic uncertainty. Post-hoc isotonic calibration improves the reliability of the resulting prediction intervals. On the MIT--Stanford dataset, BEM-SOH achieves 0.0917\% MAE and
0.9986~$R^{2}$, while calibration reduces interval width by 77\% at 0.9109 PICP. With 1.12M parameters and millisecond batched inference, BEM-SOH provides an accurate, efficient, and uncertainty-aware solution for cloud-side and BMS-gateway applications.
\end{abstract}
%


\vspace{-5mm}
\section{Introduction}
\label{sec:intro}
\vspace{-2mm}
With more than 250 million electric vehicles projected worldwide by
2030~\cite{iea_gev_2024}, lithium-ion batteries have become the
enabling technology of electrified transportation. This rapid
deployment makes reliable State-of-Health (SOH) monitoring an economic
and safety imperative for Battery Management Systems (BMS). Aging alters
capacity, internal resistance, and the threshold boundaries for safe
operation~\cite{Zhang2023ThermalRunaway}, so inaccurate SOH estimates
can lead to incorrect operating margins and, in the worst case, thermal
runaway, making accurate SOH estimation essential for maintenance,
replacement, and second-life assessment~\cite{SecondLife_SOH_review_2024}.

Experimental and model-based methods require specialized equipment or
chemistry-specific parameterization and struggle to capture nonlinear
aging, which limits their use in online BMS~\cite{xiong2018towards, yavuz2024comprehensive}.
Data-driven methods have therefore become dominant. Classical machine
learning, such as Relevance Vector Machines~\cite{chen2022online} and
Gaussian Process Regression~\cite{mu2025state}, provides uncertainty
quantification but relies on handcrafted features and scales poorly
with dataset size. Deep learning enables automatic feature learning,
but recurrent and hybrid models require complete charging curves or
incur high training costs~\cite{fan2020novel}, while Transformer-based models scale quadratically with sequence length~\cite{kuang2025estimating}.
State-Space Models (SSMs), particularly Mamba, offer linear scaling
for long-sequence modeling~\cite{gu2023mamba}, but existing SSM-based
SOH methods lack bidirectional context while also omitting principled
uncertainty estimation~\cite{shi2024mambalithium,lv2025state}.


To address this gap, we propose \textit{BEM-SOH}, a bidirectional
evidential Mamba network for calibrated and uncertainty-aware SOH
estimation. Our key contributions are:

\begin{enumerate}[leftmargin=1.2em, itemsep=0pt, topsep=1pt, parsep=0pt]
\item BEM-SOH combines multi-scale convolutions, a bidirectional
Mamba encoder, and attention pooling to capture local and long-term
degradation patterns with cycle-level interpretability.

\item An evidential regression head provides decomposed aleatoric and
epistemic uncertainty in one forward pass, with post-hoc calibration
for reliable prediction intervals.

\item On MIT--Stanford, BEM-SOH achieves 0.0917\% MAE and 0.9986~$R^{2}$,
and we assess cross-chemistry generalization on SNL NCM and NCA.
\end{enumerate}

\vspace{-5.5mm}
\section{Methodology}
\label{sec:methodology}
\vspace{-2mm}
\subsection{Problem Formulation}
\label{sec:problem_formulation}
\vspace{-2mm}
Let $c \in \{1,\ldots,C\}$ index battery cells, with $C=134$ cells from
the MIT--Stanford dataset. Each cell's degradation is a temporal
sequence indexed by charge/discharge cycle. At cycle $t$, a feature
vector $\mathbf{x}_t^{(c)} \in \mathbb{R}^{F}$ is constructed from
$F=10$ features. Given a window of $L$ consecutive cycles,
the model input is
\begin{equation}
\mathbf{X}^{(c)}
=
\left[
\mathbf{x}_{t-L+1}^{(c)},
\ldots,
\mathbf{x}_{t}^{(c)}
\right]^{\top}
\in \mathbb{R}^{L \times F}
\label{eq:input_window}
\end{equation}
and the regression target is the SOH at cycle $t$:
\begin{equation}
y^{(c)}
=
\mathrm{SOH}_{t}^{(c)}
=
\frac{Q_{t}^{(c)}}{Q_{0}^{(c)}},
\qquad
y^{(c)} \in (0,1)
\label{eq:soh_definition}
\end{equation}
where $Q_{t}^{(c)}$ is the capacity at cycle $t$ and $Q_{0}^{(c)}$ is
the reference capacity of cell $c$. The dataset is partitioned at the
cell level into $\mathcal{D}_{\mathrm{train}}$, $\mathcal{D}_{\mathrm{val}}$,
and $\mathcal{D}_{\mathrm{test}}$ with mutually exclusive cells, so that no degradation trajectory appears in more than one split. This cell-wise partitioning prevents information leakage from overlapping temporal windows of the same physical cell and provides a realistic assessment of generalization to unseen cells.

Conventional SOH estimation learns a deterministic mapping
$f_{\theta}: \mathbb{R}^{L \times F} \rightarrow (0,1)$ that produces a
single point estimate $\hat{y}=f_{\theta}(\mathbf{X})$. Such estimates
do not quantify predictive confidence~\cite{amini2020deep}, and
faithfully assessing uncertainty is critical in safety-relevant
regression tasks~\cite{kuleshov2018accurate}. We therefore formulate SOH estimation as an uncertainty-aware regression problem that yields a predictive distribution
\begin{equation}
p_{\theta}(y \mid \mathbf{X})
\end{equation}
from which both the expected SOH and its associated uncertainty are
obtained.

\vspace{-4mm}
\subsection{Data Preparation}
\label{sec:data_preparation}
\vspace{-2mm}

The MIT--Stanford Battery Cycle Life Dataset~\cite{severson2019data}
contains LFP/graphite cells (A123 APR18650M1A, 1.1~Ah, 3.3~V) cycled
to failure under one- or two-step fast-charging policies
$C_1(Q_1)$--$C_2$, where $C_1$ and $C_2$ are constant-current rates and $Q_1$ is the SOC at which the current switches. The dataset spans three batches with different charging policies and provides voltage, current, capacity, energy, temperature, and internal-resistance measurements.

Preprocessing removed the formation cycle, constrained implausible values,
filtered extreme capacity and DC resistance using an interquartile
criterion ($k=3$), smoothed temperature with a median filter (window~5), filled missing values, and batch-normalized internal resistance across pulse durations. The split was performed at the physical-cell level to prevent leakage. After preprocessing, 134 cells and 113{,}896 cycle records remain (SOH 76.1--100\%), split into 93 training cells, 13 validation cells, and 28 test cells.


The SOH target is computed per cycle from discharge capacity:
\begin{equation}
\mathrm{SOH}_i =
\frac{Q_i}{Q_{\mathrm{init}}},
\qquad
Q_{\mathrm{init}} =
\frac{1}{5}\sum_{j=1}^{5} Q_j,
\label{eq:soh_target}
\end{equation}
where $Q_i$ is the discharge capacity at cycle $i$ and $Q_{\mathrm{init}}$
is the mean over the first five valid cycles. Because the split is
performed by physical cell rather than by batch or protocol, each subset
contains cells from all three charging strategies.

\vspace{-5.5mm}
\subsection{Feature Engineering}
\label{sec:feature_engineering}
\vspace{-2mm}
Ten features were selected based on three criteria: physical relevance
to degradation, availability from real-time BMS measurements, and
avoidance of target leakage. They are listed in
Table~\ref{tab:feature_engineering} and grouped into direct BMS
measurements, lagged coulombic-efficiency indicators, and per-cell
relative features.

\begin{table}[!ht]
\centering
\caption{Selected input features for battery SOH estimation.}
\label{tab:feature_engineering}
\vspace{-2mm}
\footnotesize
\setlength{\tabcolsep}{3pt}
\renewcommand{\arraystretch}{0.9}
\begin{tabular}{c l c l}
\hline
\textbf{No.} & \textbf{Feature} & \textbf{Symbol} & \textbf{Category} \\
\hline
1  & DC internal resistance        & DCIR          & Electrical \\
2  & Average cell temperature      & $T_{\mathrm{avg}}$ & Thermal \\
3  & Charge capacity               & $C_{\mathrm{chg}}$ & Electrical \\
4  & Charge energy                 & $E_{\mathrm{chg}}$ & Electrical \\
5  & Coulombic efficiency (lag 1)  & $\mathrm{CE}_{t-1}$ & Efficiency \\
6  & Coulombic efficiency (lag 2)  & $\mathrm{CE}_{t-2}$ & Efficiency \\
7  & Relative capacity             & $C_{\mathrm{rel}}$ & Relative \\
8  & Relative energy               & $E_{\mathrm{rel}}$ & Relative \\
9  & Relative internal resistance  & $IR_{\mathrm{rel}}$ & Relative \\
10 & Normalized cycle position     & $p_{\mathrm{cyc}}$ & Temporal \\
\hline
\end{tabular}
\end{table}

\textbf{Direct BMS measurements:} DC internal resistance, average cell
temperature, charge capacity, and charge energy are either measured or
routinely computed by a BMS. Unlike discharge-based quantities, they are
available during normal charging, which supports real-time SOH
estimation.

\textbf{Lagged coulombic efficiency:} Coulombic efficiency (CE) is the
ratio of discharge to charge capacity. The model uses $\mathrm{CE}_{t-1}$
and $\mathrm{CE}_{t-2}$ rather than the current-cycle CE, because the
current discharge capacity is directly tied to the SOH target and
would introduce target leakage. The two lagged values capture both the
current efficiency state and its evolution.

\textbf{Per-cell relative features:} Relative capacity, relative energy, and relative internal resistance express the current value of each quantity as a fractional deviation from the corresponding initial value of the same cell, which reduces manufacturing variability and allows degradation trends to be compared across cells. Normalized cycle position expresses the current cycle index as a fraction of the cell's lifespan, using its first and last cycle indices as the lower and upper bounds.

\vspace{-4mm}
\subsection{Proposed Architecture}
\label{sec:proposed_method}
\begin{figure*}[!t]
    \centering
    \includegraphics[width=\textwidth]{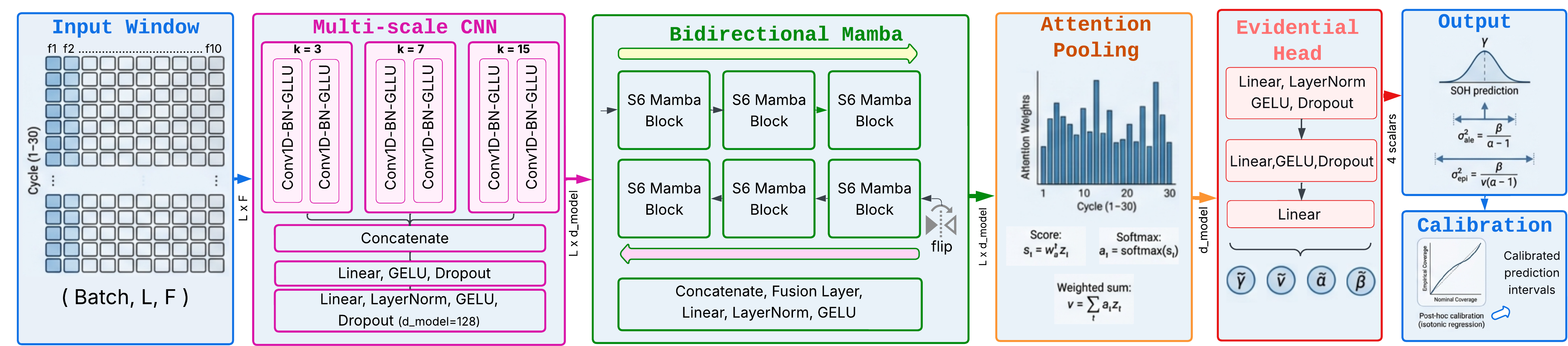}
    \caption{Overall architecture of BEM-SOH.}
    \vspace{-5mm}
    \label{fig:overall_architecture}
\end{figure*}

\vspace{-2mm}
BEM-SOH processes an input window $\mathbf{X}\in\mathbb{R}^{L\times F}$
through four stages: multi-scale convolutional feature extraction,
bidirectional Mamba encoding, attention-based temporal pooling, and an
evidential regression head. The overall architecture is shown in
Fig.~\ref{fig:overall_architecture}.

\textbf{Multi-Scale Convolutional Extraction:} Degradation patterns emerge at different temporal scales:
short-term fluctuations appear at the cycle level, while longer
receptive fields capture medium- and long-range trends. Three parallel one-dimensional convolution branches with kernel sizes $k\in\{3,7,15\}$ and channel widths $\{32,64,128\}$ are therefore applied to $\mathbf{X}$, each consisting of two convolution--batch normalization--GELU blocks:
\begin{equation}
\mathbf{h}^{(k)}
=
\mathrm{GELU}\!\left(\mathrm{BN}\!\left(\mathrm{Conv}_k
\!\left(\mathrm{GELU}\!\left(\mathrm{BN}\!\left(\mathrm{Conv}_k(\mathbf{X})\right)\right)\right)\right)\right).
\label{eq:cnn_branches}
\end{equation}
The three outputs are concatenated and projected to the model
dimension,
\begin{equation}
\begin{split}
\mathbf{z}^{(0)}
=
\mathrm{LayerNorm}\!\Bigl[
&\mathrm{GELU}\!\Bigl(
W_{\mathrm{in}}\,\mathrm{Dropout}\!\bigl[
\mathrm{GELU}\!\bigl(
W_{\mathrm{proj}}\, \\
&\qquad [\mathbf{h}^{(3)}\Vert\mathbf{h}^{(7)}\Vert\mathbf{h}^{(15)}]
\bigr)\bigr]
\Bigr)
\Bigr],
\end{split}
\label{eq:cnn_output}
\end{equation}
with $\mathbf{z}^{(0)}\in\mathbb{R}^{L\times d_{\mathrm{model}}}$ and
$d_{\mathrm{model}}=128$. This preserves the temporal resolution while
enriching each cycle with local context at multiple receptive-field
sizes.


\textbf{Bidirectional Mamba Encoder:} While the convolutional module
captures local patterns, SOH estimation also requires dependencies
across the observation window. We therefore use a bidirectional
Mamba encoder based on selective state-space modeling~\cite{gu2023mamba}.
For an input $\mathbf{x}_t$, the continuous-time state-space dynamics are
\begin{equation}
\mathbf{h}'(t) = A\mathbf{h}(t)+B\mathbf{x}(t),
\qquad
\mathbf{y}(t) = C\mathbf{h}(t)+D\mathbf{x}(t),
\end{equation}

where $B$, $C$, and the discretization step size $\Delta$ are
input-dependent, allowing the model to selectively propagate or forget
information along the sequence, while $A$ and $D$ are learned
parameters.


Two independent Mamba stacks process the sequence in opposite
directions:
\begin{equation}
\mathbf{z}_{\rightarrow} = \mathrm{Mamba}_{\rightarrow}(\mathbf{z}^{(0)}),
\qquad
\mathbf{z}_{\leftarrow} = \mathrm{Flip}\!\left[\mathrm{Mamba}_{\leftarrow}\!\left(\mathrm{Flip}(\mathbf{z}^{(0)})\right)\right].
\label{eq:bidirectional_mamba}
\end{equation}
The two representations are concatenated and fused back to the model
dimension:
\begin{equation}
\mathbf{z}
=
\mathrm{GELU}\!\left[
\mathrm{LayerNorm}\!\left(
W_{\mathrm{fuse}}\,[\mathbf{z}_{\rightarrow}\Vert\mathbf{z}_{\leftarrow}]
\right)
\right]
\in \mathbb{R}^{L\times d_{\mathrm{model}}}.
\label{eq:bidirectional_fusion}
\end{equation}
Each direction contains three stacked Mamba blocks with state dimension
$d_{\mathrm{state}}=16$. Because the complete input window is available when estimating the SOH of its terminal cycle, bidirectional context is well suited to capture degradation regime transitions such as knee points. In terms of complexity, a Mamba layer scales as $\mathcal{O}(L\,d_{\mathrm{inner}}\,N)$, where $L$ is the sequence length, $d_{\mathrm{inner}}$ is the internal feature dimension, and $N$ is the state dimension. Thus, with the state and model dimensions fixed, the computational cost grows linearly with the sequence length~\cite{gu2023mamba}. Bidirectional encoding requires two state-space passes, which increases only the constant factor and leaves the asymptotic dependence on $L$ unchanged.


\textbf{Attention-Based Temporal Pooling:} The encoder produces a sequence $\mathbf{z}=[\mathbf{z}_1,\ldots,\mathbf{z}_L]$, one vector per cycle in the input window. The evidential head requires a fixed-dimensional input, so the cycle-level representations are aggregated by a learnable attention mechanism:
\begin{equation}
s_t = \mathbf{w}_a^{\top}\mathbf{z}_t,
\qquad
a_t = \frac{\exp(s_t)}{\sum_{\tau=1}^{L}\exp(s_\tau)},
\qquad
\mathbf{v} = \sum_{t=1}^{L} a_t\mathbf{z}_t.
\label{eq:attention_pooling}
\end{equation}
For each cycle, a scalar score $s_t$ is computed as the dot product
between the learned attention vector $\mathbf{w}_a$ and the cycle
representation $\mathbf{z}_t$. These scores are normalized by a
softmax into weights $a_t$ that sum to one, and the pooled
representation $\mathbf{v}$ is their weighted sum over all cycles.



\textbf{Evidential Regression Head:} The pooled representation $\mathbf{v}$ is mapped to the four
parameters of a Normal--Inverse-Gamma (NIG) distribution by a
lightweight two-layer multilayer perceptron (MLP), following the deep
evidential regression framework of Amini et al.~\cite{amini2020deep}:
\begin{equation}
[\tilde{\gamma},\tilde{\nu},\tilde{\alpha},\tilde{\beta}]
=
W_2\,\mathrm{GELU}(W_1\mathbf{v}),
\label{eq:evidential_mlp}
\end{equation}
followed by parameter-specific activations that enforce the required
mathematical constraints:
\begin{equation}
\gamma = \sigma(\tilde{\gamma}),
\qquad
\nu = \min[\mathrm{softplus}(\tilde{\nu}),50]+\epsilon,
\label{eq:evidential_activations_1}
\end{equation}
\begin{equation}
\alpha = \min[\mathrm{softplus}(\tilde{\alpha}),50]+1+\epsilon,
\qquad
\beta = \mathrm{softplus}(\tilde{\beta})+\epsilon,
\label{eq:evidential_activations_2}
\end{equation}
where $\epsilon = 10^{-6}$ is a small constant for numerical stability
and the upper bound of $50$ on $\nu$ and $\alpha$ prevents uncontrolled
evidence growth. The predicted SOH is the distribution mean
$\hat{y}=\gamma$, while the aleatoric and epistemic variances follow
from the Normal--Inverse-Gamma parameterization as
$\sigma^{2}_{\mathrm{ale}}=\beta/(\alpha-1)$ and
$\sigma^{2}_{\mathrm{epi}}=\beta/[\nu(\alpha-1)]$~\cite{amini2020deep}.
Here $\sigma^{2}_{\mathrm{ale}}$ captures intrinsic measurement noise
and cell-to-cell variability, whereas $\sigma^{2}_{\mathrm{epi}}$
reflects model ignorance in degradation regimes that are
underrepresented in the training data. All four parameters are
produced in a single forward pass, so no sampling or ensembles are
required at inference.

We train with the NIG negative log-likelihood~\cite{amini2020deep}
plus an evidence regularizer and an always-on MSE anchor term, since
the NLL alone can stall accuracy by inflating the evidence without
improving the point prediction~\cite{oh2022improving}. The evidence
regularizer weight $\lambda$ is annealed from $0.01$ to $0.05$, and a
10-epoch MSE-only warmup precedes the full objective.


\textbf{Post-Hoc Calibration:} Maximizing the NIG likelihood does not guarantee calibrated predictive intervals: a nominal confidence level need not match empirical coverage on unseen data~\cite{kuleshov2018accurate}. We therefore reserve the validation set $\mathcal{D}_{\mathrm{val}}$ for a post-hoc calibration stage applied after training. An isotonic regression mapping $T_{\phi}:[0,1]\rightarrow[0,1]$ is fitted to map nominal confidence levels to their empirical coverage,
and is then applied to the uncertainty intervals produced by the trained model. Calibrated intervals are evaluated on the held-out test set without further model adaptation.



\vspace{-4mm}
\section{Experimental Setup}
\label{sec:experimental_setup}
\vspace{-2mm}
The model is trained using AdamW with a learning rate of $2\times10^{-4}$ and weight decay of $10^{-4}$, with a batch size of 256 for up to 120 epochs. A 10-epoch linear warm-up followed by cosine annealing is used for learning-rate scheduling, with gradient clipping at 1.0 and early
stopping after 25 epochs without validation improvement. Input
sequences are generated using a sliding window with stride 2. To emphasize degradation behavior, samples with $\mathrm{SOH} < 0.90$ receive a threefold loss weight. All experiments are implemented in PyTorch and trained on an NVIDIA RTX~3070~Ti Laptop GPU.

The ablation variants use identical data splits, input features, and training conditions to isolate the contribution of individual components. Performance is evaluated using mean absolute error (MAE), root-mean-square error (RMSE), and the  coefficient of determination ($R^2$). For uncertainty estimation, interval coverage is assessed using the prediction interval coverage probability (PICP), while interval width is measured by the prediction interval normalized width (PINW).

\vspace{-4.8mm}
\subsection{Ablation Study}
\label{sec:ablation_study}
\vspace{-3mm}
We first examine the input window length, then isolate the contribution of each architectural component. 

Although longer windows provide more historical context, shorter windows perform better in our setting. As shown in
Table~\ref{tab:window_ablation}, $L=30$ achieves the best point-estimation accuracy and the sharpest calibrated intervals, while $L=40$ is unexpectedly the weakest. We therefore adopt $L=30$ for all final experiments.

\begin{table}[!ht]
\centering
\caption{Window-length ablation.}
\label{tab:window_ablation}
\vspace{-2mm}
\footnotesize
\setlength{\tabcolsep}{2pt}
\renewcommand{\arraystretch}{0.9}
\begin{tabular}{c c c c c c}
\hline
\textbf{\(L\)} & \textbf{MAE} & \textbf{\(R^2\)} &
\textbf{PICP (cal)} & \textbf{PINW (cal)} & \textbf{Windows} \\
\hline
20 & 0.1312 & 0.9972 & 0.8934 & 0.0210 & 11{,}851 \\
30 & \textbf{0.0917} & \textbf{0.9986} & \textbf{0.9109} & \textbf{0.0175} & 11{,}706 \\
40 & 0.1711 & 0.9942 & 0.9100 & 0.0276 & 11{,}561 \\
50 & 0.1156 & 0.9967 & 0.9432 & 0.0226 & 11{,}416 \\
\hline
\end{tabular}
\end{table}

Using $L=30$, we compare seven configurations (Table~\ref{tab:ablation_results}).
A is the causal Gaussian baseline: a unidirectional Mamba encoder with a Gaussian-NLL head. B adds bidirectional encoding, running the selective SSM forward and backward and fusing the two views, while keeping the Gaussian head.
C keeps the causal encoder but replaces the Gaussian head with an evidential (NIG) head that predicts aleatoric and epistemic uncertainty in one pass. D combines both changes---bidirectional encoding and the evidential head---and
is the uncalibrated backbone. E ablates the front end, replacing the multi-scale CNN with a single-scale one; F ablates the pooling, replacing attention pooling with mean pooling. G applies post-hoc isotonic calibration
to D and is the full proposed architecture. Since calibration leaves point predictions unchanged, G matches D on MAE and $R^2$ and differs only in PICP/PINW.

Bidirectional encoding contributes most when paired with the evidential
head: the combination in D improves MAE by \textbf{27.1\%} over the
baseline A, while B alone does not. Evidential regression reduces PINW
by \textbf{23--29\%}; removing the multi-scale CNN degrades MAE the
most (\textbf{53.3\%}, D $\rightarrow$ E); mean pooling costs
\textbf{38.8\%} MAE (D $\rightarrow$ F); and post-hoc calibration
corrects the overconfident raw intervals while tightening them by
\textbf{77\%} in PINW ($0.0760 \rightarrow 0.0175$), with no loss in
point accuracy.

\begin{table}[!ht]
\centering
\caption{Architecture-level ablation.}
\label{tab:ablation_results}
\vspace{-2mm}
\footnotesize
\setlength{\tabcolsep}{2pt}
\renewcommand{\arraystretch}{0.9}
\begin{tabular}{c l c c c c}
\hline
\textbf{ID} & \textbf{Config.} & \textbf{MAE (\%)} & \textbf{\(R^2\)} &
\textbf{PICP} & \textbf{PINW} \\
\hline
A & Causal + Gaussian      & 0.1258 & 0.99772 & 0.9974 & 0.0986 \\
B & Bidir. + Gaussian      & 0.1289 & 0.99746 & 0.9970 & 0.0990 \\
C & Causal + Evidential    & 0.1505 & 0.99616 & 0.9902 & 0.0703 \\
D & Bidir. + Evidential    & \textbf{0.0917} & \textbf{0.99864} & 0.9958 & 0.0760 \\
E & Single-scale + Bi+Evi  & 0.1406 & 0.99664 & 0.9941 & 0.0715 \\
F & Mean-pool + Bi+Evi     & 0.1273 & 0.99634 & 0.9929 & 0.0770 \\
G & D + Calibration        & \textbf{0.0917} & \textbf{0.99864} & \textbf{0.9109} & \textbf{0.0175} \\
\hline
\end{tabular}
\end{table}

\vspace{-2mm}
\subsection{Final Results and Discussion}
\label{sec:results}
\vspace{-2mm}
BEM-SOH achieves strong point accuracy on the held-out test set (MAE $0.0917\%$, $R^{2}$ $0.9986$, MAPE below $0.1\%$), while post-hoc calibration reduces the prediction interval width by $77\%$ and brings coverage to $0.9109$, close to the $90\%$ nominal level. The uncertainty decomposition attributes residual error primarily to data noise: aleatoric variance exceeds epistemic variance by a factor of $6.40$, suggesting that further accuracy gains would require improved sensing or preprocessing rather than additional data. With $1.12$M parameters and batched inference at $0.23$~ms/sample (batch~256), BEM-SOH is suitable for cloud-side and BMS-gateway deployment.

\begin{figure}[!t]
    \centering
    \includegraphics[width=\columnwidth]{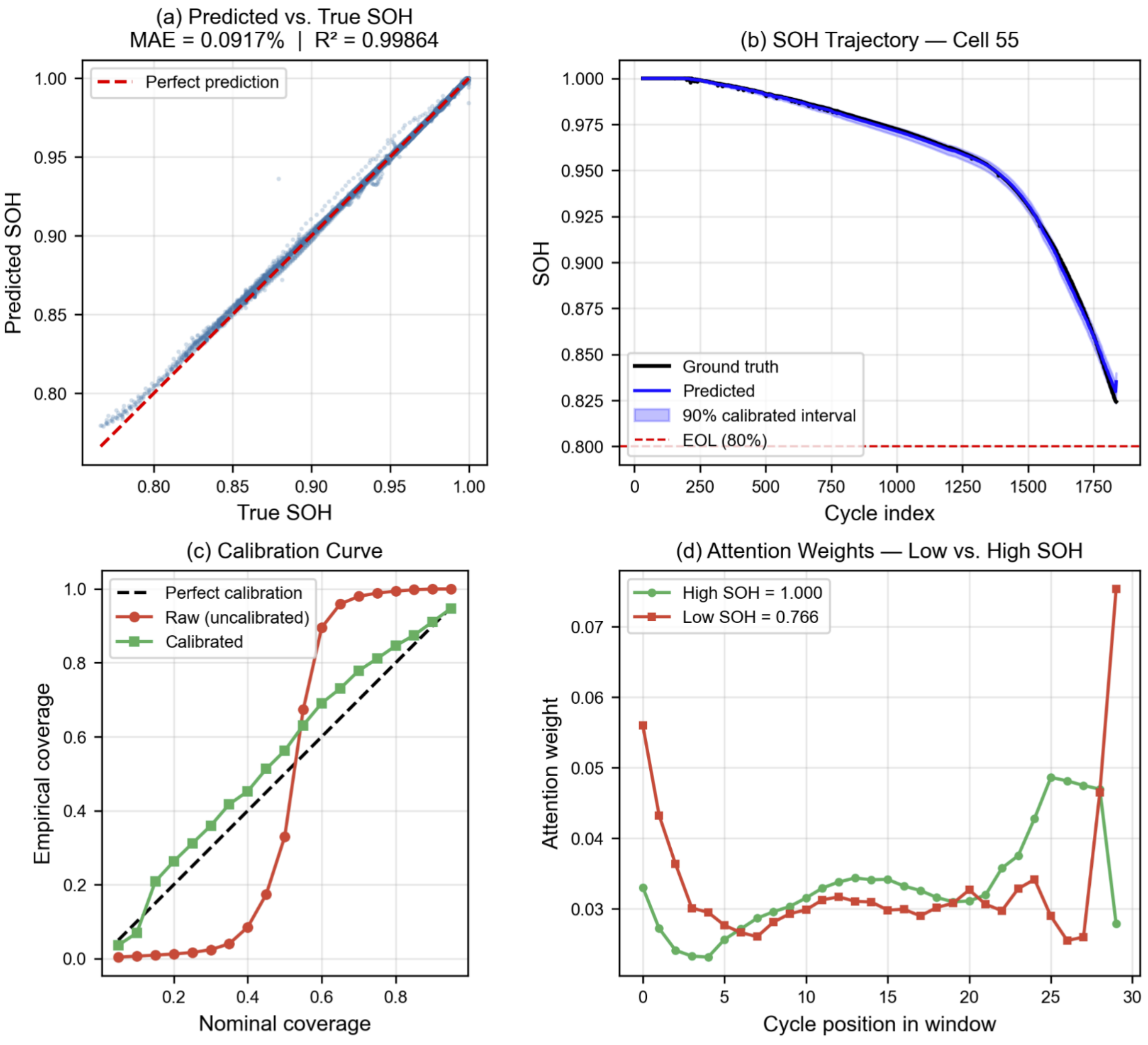}
    \vspace{-3mm}
    \caption{Visual summary of BEM-SOH on the held-out test set.
    (a) Predicted vs.\ true SOH with the $y=x$ diagonal.
    (b) Predicted SOH trajectory for cell~55 with the calibrated
    $90\%$ prediction interval.
    (c) Calibration curve before and after isotonic regression.
    (d) Attention weights over the window for a high-SOH and a
    low-SOH sample.}
    \vspace{-1mm}
    \label{fig:final_results}
\end{figure}

Table~\ref{tab:final_results} reports the final performance of BEM-SOH
with $L=30$ on the held-out test set. Point accuracy is high
(MAE $=0.0917\%$, $R^{2}=0.9986$, and MAPE stays below $0.1\%$). Raw
intervals are over-conservative ($\mathrm{PICP}=0.9958$), but post-hoc
calibration brings coverage to $0.9109$, close to the $90\%$ nominal
level, while reducing PINW from $0.0760$ to $0.0175$, the sharpest
interval among all window sizes.
\begin{table}[H]
\centering
\caption{Final results of BEM-SOH ($L=30$). Bold marks the primary
metrics and calibrated values.}
\label{tab:final_results}
\vspace{-2mm}
\footnotesize
\setlength{\tabcolsep}{3pt}
\renewcommand{\arraystretch}{0.9}
\begin{tabular}{l l l}
\hline
\textbf{Category} & \textbf{Metric} & \textbf{Value} \\
\hline
\textbf{Accuracy}  & MAE (\%)   & \textbf{0.0917} \\
                   & RMSE (\%)  & 0.1655 \\
                   & MAPE (\%)  & 0.0999 \\
                   & $R^{2}$    & \textbf{0.9986} \\
\hline
\textbf{Uncertainty} & PICP (raw / cal) & 0.9958 / \textbf{0.9109} \\
                     & PINW (raw / cal) & 0.0760 / \textbf{0.0175} \\
                     & Aleatoric var.   & $3.97\times10^{-5}$ \\
                     & Epistemic var.   & $6.20\times10^{-6}$ \\
\hline
\textbf{Deployment} & Parameters           & 1{,}120{,}485 \\
                    & Model size           & 4.321 MB \\
                    & Amortized latency (b=1/32/256) & 19.87 / 0.64 / 0.23 ms/sample \\
                    & Throughput (b=256)   & 4{,}294 samples/s \\
\hline

\end{tabular}
\end{table}
Figure~\ref{fig:final_results} provides a visual summary.
Predictions cluster tightly along the diagonal across the full SOH
range (a), the trajectory of a representative cell is tracked
accurately with a near-invisible calibrated interval (b), and the
calibration curve confirms that isotonic regression corrects the
over-coverage of the raw intervals (c). Attention is adaptive:
high-SOH samples use broad context, whereas low-SOH samples focus on
the most recent cycles (d).

\vspace{-4.9mm}

\subsection{BEM-SOH Generalization}
\label{sec:generalization}
\vspace{-3mm}
To assess cross-chemistry generalization, BEM-SOH is evaluated on SNL NCM
(22 cells) and SNL NCA (18 cells) from the Battery Archive~\cite{batteryarchive},
using the same architecture and training procedure with cell-level
cross-validation (5-fold NCM, 3-fold NCA). Since SNL lacks DCIR,
\texttt{voltage\_range} is used as a polarization proxy, resulting in nine
input features. As shown in Table~\ref{tab:generalization}, BEM-SOH
achieves MAE of $1.11\pm0.19\%$ and $1.59\pm0.25\%$ on NCM and NCA,
respectively, with $R^2$ values of $0.892$ and $0.936$. Despite the smaller
datasets and different chemistries, calibrated intervals remain effective,
with PICP of $0.893$ and $0.854$. The consistent architecture and training
procedure across LFP, NCM, and NCA indicate that the framework can capture
degradation patterns beyond the training chemistry.

\begin{table}[!ht]
\centering
\caption{Cross-chemistry generalization. SNL results are mean~$\pm$~std across folds.}
\label{tab:generalization}
\vspace{-2mm}
\footnotesize
\setlength{\tabcolsep}{3pt}
\renewcommand{\arraystretch}{0.9}
\begin{adjustbox}{width=\linewidth}
\begin{tabular}{l c c c c c}
\hline
\textbf{Dataset} & \textbf{Cells} & \textbf{Feat.} &
\textbf{MAE (\%)} & \textbf{$R^2$} & \textbf{PICP} \\
\hline
MIT--Stanford (LFP) & 134 & 10 &
\textbf{0.0917} & \textbf{0.9986} & \textbf{0.9109} \\
SNL NCM & 22 & 9 &
1.11 $\pm$ 0.19 & 0.892 $\pm$ 0.053 & 0.893 $\pm$ 0.068 \\
SNL NCA & 18 & 9 &
1.59 $\pm$ 0.25 & 0.936 $\pm$ 0.003 & 0.854 $\pm$ 0.067 \\
\hline
\end{tabular}
\end{adjustbox}
\end{table}

\vspace{-3mm}
\subsection{Comparison with State of the Art}
\label{sec:sota}
\vspace{-2mm}
Table~\ref{tab:sota_unified} compares BEM-SOH with two recent
methods: Tao et~al.~\cite{tao2024data}, a Bi-LSTM, and Kuang et
al.~\cite{kuang2025estimating}, an Informer-based model. Although Tao
et al.\ report a lower MAE on a single cell, their evaluation uses only
four cells with a chronological within-cell split, so training and
test data come from the same physical cell. This introduces possible
data leakage and makes their protocol less rigorous than the strict
cell-level split used here. Kuang et al.\ use more cells but do not
specify their split strategy. Beyond accuracy, only BEM-SOH reports
uncertainty decomposition, calibration, and deployment metrics.

\begin{table}[!ht]
\centering
\caption{Comparison with recent methods on MIT--Stanford.}
\label{tab:sota_unified}
\vspace{-2mm}
\footnotesize
\setlength{\tabcolsep}{2pt}
\renewcommand{\arraystretch}{0.9}
\begin{tabular}{l c c c}
\hline
\textbf{Criterion} & \textbf{Tao}~\cite{tao2024data} &
\textbf{Kuang}~\cite{kuang2025estimating} & \textbf{Ours} \\
\hline
Cells used          & 4   & 124    & \textbf{134} \\
Split strategy      & Chronological & n.s. & \textbf{Cell-level} \\
MAE (\%)            & 0.0893$^{\dagger}$ & 0.577 & \textbf{0.0917} \\
RMSE (\%)           & N/R & 0.649  & \textbf{0.1655} \\
$R^{2}$             & N/R & 0.9724   & \textbf{0.9986} \\
UQ decomposition    & No  & No     & \textbf{Yes} \\
Calibration         & No  & No     & \textbf{Yes} \\
Deployment metrics  & No  & No     & \textbf{Yes} \\
\hline
\multicolumn{4}{l}{\footnotesize $^\dagger$Single-cell result.} \\
\multicolumn{4}{l}{\footnotesize N/R: not reported. n.s.: not specified.} \\
\end{tabular}
\end{table}

\vspace{-6mm}
\section{Conclusion}
\label{sec:conclusion}
\vspace{-3mm}

This work presents BEM-SOH, an efficient framework for reliable
battery State-of-Health estimation that jointly captures degradation
dynamics and predictive uncertainty. By combining multi-scale temporal
feature extraction, bidirectional long-range modeling, attention-based
aggregation, and evidential regression, BEM-SOH provides SOH estimates
with a decomposition of predictive uncertainty, while post-hoc
calibration improves interval reliability. Its behavior across battery
chemistries indicates that the framework captures degradation patterns
that transfer to unseen chemistries, though with degraded accuracy
relative to the training chemistry. Future work will focus on online
calibration and adaptive uncertainty modeling.

\section{Acknowledgements}
\label{sec:acknowledgements}
This project is funded by the European Union and the Hauts-de-France Region.

\bibliographystyle{IEEEbib}
\bibliography{strings,refs}

\end{document}